\documentclass[runningheads]{llncs}
\usepackage[T1]{fontenc}
\usepackage{amsmath,amssymb}
\usepackage{newtxtext}
\usepackage[varvw]{newtxmath}
\usepackage{graphicx}
\usepackage{cite}
\usepackage{multirow}
\usepackage[colorlinks=true,allcolors=blue]{hyperref}
\begin{document}
\title{Anatomy in the Loop: Prior-Guided Multi-Agent Vision-Language Reasoning for Complex Pancreas and Incidental Cyst Assessment on MRI}
\titlerunning{PanAgent}
\author{Hanyi Zhang\inst{1} \and
Zs\'{o}fia Somogyin\'{e} Nagy\inst{1,2} \and
Weilu Chai\inst{1,3} \and
Johannes Haubold\inst{4} \and
Christoph M. Friedrich\inst{5,6} \and
B\"{o}rge Schmidt\inst{6} \and
Fabian Bamberg\inst{7} \and
Christopher L. Schlett\inst{7} \and
Marco Reisert\inst{8} \and
Anna K\"{o}ttgen\inst{9} \and
Thoralf Niendorf\inst{10,11} \and
Tobias Pischon\inst{12} \and
Michael Leitzmann\inst{13} \and
Henry V\"{o}lzke\inst{14} \and
Mark Oliver Wielp\"{u}tz\inst{15} \and
Andreas Teufel\inst{16} \and
Thomas Keil\inst{17,18,19} \and
Lilian Krist\inst{17} \and
Rafael Mikolajczyk\inst{20} \and
Miriam Klau\ss\inst{1} \and
Hans-Ulrich Kauczor\inst{1} \and
Philipp Mayer\inst{1} \and
Bettina K. Budai\inst{1}\thanks{Corresponding author.}}
\authorrunning{H. Zhang et al.}
\institute{Clinic for Diagnostic and Interventional Radiology, Heidelberg University Hospital, Medical Faculty of Heidelberg University, Heidelberg, Germany \and
Department of Radiology, Medical Imaging Centre, Semmelweis University, Budapest, Hungary \and
Department of Ultrasound Medicine, The First Affiliated Hospital, Zhejiang University School of Medicine, Hangzhou, Zhejiang, China \and
Institute of Diagnostic and Interventional Radiology and Neuroradiology, University Hospital Essen, University of Duisburg-Essen, Essen, Germany \and
Department of Computer Science, University of Applied Sciences and Arts Dortmund, Dortmund, Germany \and
Institute for Medical Informatics, Biometry and Epidemiology, University Hospital Essen, University of Duisburg-Essen, Essen, Germany \and
Department of Radiology, Medical Center and Faculty of Medicine -- University of Freiburg, Freiburg, Germany \and
Medical Physics and Functional Neurosurgery, Medical Center and Faculty of Medicine -- University of Freiburg, Freiburg, Germany \and
Institute of Epidemiology and Prevention, Medical Center and Faculty of Medicine -- University of Freiburg, Freiburg, Germany \and
Berlin Ultrahigh Field Facility (B.U.F.F.), Max Delbr\"{u}ck Center for Molecular Medicine in the Helmholtz Association, Berlin, Germany \and
Charit\'{e} -- Universit\"{a}tsmedizin Berlin, Berlin, Germany \and
Max Delbr\"{u}ck Center for Molecular Medicine in the Helmholtz Association, Berlin-Buch, Germany \and
Institute for Epidemiology and Preventive Medicine, University of Regensburg, Regensburg, Germany \and
Institute for Community Medicine, University Medicine Greifswald, Greifswald, Germany \and
Department of Diagnostic and Interventional Radiology, University Medicine Greifswald, Greifswald, Germany \and
Department of Internal Medicine A, University Medicine Greifswald, Greifswald, Germany \and
Institute of Social Medicine, Epidemiology and Health Economics, Charit\'{e} -- University Medical Center Berlin, Berlin, Germany \and
Institute of Clinical Epidemiology and Biometry, University of W\"{u}rzburg, W\"{u}rzburg, Germany \and
State Institute of Health I, Bavarian Health and Food Safety Authority, Erlangen, Germany \and
Institute of Medical Epidemiology, Biometrics, and Informatics, Medical Faculty of Martin Luther University Halle-Wittenberg, Halle (Saale), Germany}
\maketitle
\begin{abstract}
Pancreatic cancer is one of the most lethal malignancies: owing to nonspecific early symptoms, it is usually diagnosed at an advanced stage, resulting in poor survival. Pancreatic cystic lesions (PCLs), some of which can progress to pancreatic cancer, and changes of the ductal system are important imaging indicators for early diagnosis. Although magnetic resonance imaging (MRI) is free of ionizing radiation and offers superior soft-tissue contrast, most existing studies rely on computed tomography (CT), and MRI remains underexplored. Moreover, a comprehensive assessment of the pancreas requires evaluating PCLs together with the main pancreatic duct (MPD) and the common bile duct (CBD). However, to the best of our knowledge, no existing work on MRI assesses all three jointly. In this work, we develop a prior-guided multi-agent system for pancreatic anatomy analysis on MRI. First, we train an anatomy-aware deep learning framework on a large population-based cohort to segment the pancreas, PCLs, MPD and CBD using expert annotations. Second, we leverage anatomical priors to guide a vision-language model (VLM) in refining the segmentation. Finally, we integrate these components into a multi-agent framework equipped with a clinical knowledge base, which takes a radiologist's free-text query as input and returns the corresponding image-based assessment. To evaluate the system, we further construct a visual question-answering (VQA) benchmark for common pancreatic findings. Our results show that the system accurately segments all four anatomical structures and that VLM-guided refinement overcomes the limitations of purely vision-based models, increasing the PCL detection precision from 0.61 to 0.72. On the VQA benchmark, PanAgent achieves a mean balanced accuracy of 0.75, compared with at most 0.56 for nine open-weight VLM baselines. Moreover, the agents are designed to reason in a radiologist-like manner: they plan the required measurements, verify the evidence on the image and apply guideline criteria, so that each answer is grounded in quantitative measurements, evidence images and cited clinical criteria.
\end{abstract}
\section{Introduction}
Pancreatic cancer ranks as the third leading cause of cancer-related death; its incidence has risen by approximately 1\% per year over the past decade, and its 5-year survival rate remains as low as 13\%~\cite{siegel2026}. Since a subset of pancreatic cancers arises from pancreatic cystic lesions (PCLs), especially intraductal papillary mucinous neoplasms (IPMNs)~\cite{scholten2018}, early detection of PCLs offers an opportunity for timely intervention before malignant transformation. Beyond the morphology of the PCLs themselves, the ductal system provides further risk indicators: according to the Kyoto guidelines~\cite{ohtsuka2024}, dilation of the main pancreatic duct (MPD) is a worrisome feature at 5--9\,mm and a high-risk stigma at $\geq$10\,mm in IPMN patients. Obstructive jaundice in a patient with a PCL of the pancreatic head is also a high-risk stigma caused by biliary obstruction which often manifests as distal dilation of the common bile duct (CBD). Thus the CBD should be assessed together with the location of the PCL. However, despite their clinical importance, the detection and annotation of PCLs and the measurement of duct dilation remain challenging and time-consuming for radiologists. Therefore, automated frameworks are needed to reduce the radiologists' workload.

Most existing work on automated PCL analysis has been developed on computed tomography (CT). Zhou et al.~\cite{zhou2017} developed a PCL segmentation model on CT that uses pancreas segmentation as auxiliary supervision. Abel et al.~\cite{abel2021} proposed a two-step nnU-Net~\cite{isensee2021} that first localizes the pancreas and then detects PCLs within it; notably, they annotated the MPD as a separate class, since it can resemble a cyst and mislead the model. Duh et al.~\cite{duh2023} further reduced false positives by post-processing based on the expected position of the pancreas. These studies indicate that anatomical context, i.e., the pancreas and its ducts, is essential for reliable PCL detection. However, CT involves ionizing radiation, whereas magnetic resonance imaging (MRI) is free of ionizing radiation and offers superior soft-tissue contrast, which makes it well-suited for the repeated follow-up of PCLs. In contrast, only a few studies have addressed automated PCL segmentation on MRI. Wang et al.~\cite{wang2024} trained 2D and 3D U-Nets~\cite{unet_ori} on T2-weighted scans of patients with autosomal dominant polycystic kidney disease, a specific disease cohort rather than the general population, increasing the susceptibility to selection bias; they also reported that tortuous pancreatic ducts and dilated CBDs caused false-positive detections. Mazor et al.~\cite{mazor2024} proposed a cascaded pipeline that localizes the pancreas on axial T2-weighted turbo spin-echo images and segments cysts on coronal magnetic resonance cholangiopancreatography (MRCP); however, MRCP is not routinely included in standard abdominal MRI protocols. A recent anatomy-aware framework~\cite{zhang2026pclsegnetanatomyawaredeeplearning} segments PCLs on routine T2-weighted MRI in a population-based cohort, but does not consider the ductal system. To the best of our knowledge, no existing work on MRI jointly segments and assesses PCLs together with the MPD and the CBD. Beyond segmentation, a mask of a PCL only provides voxel-wise labels and does not by itself answer the clinical questions that radiologists ask, such as whether the bile duct is dilated, or how large the largest cyst is and where it is located. Bridging this gap requires medical reasoning: identifying the relevant structures, measuring them reliably and interpreting the measurements against guideline criteria and patient characteristics such as age.

To address these challenges, we propose PanAgent, a multi-agent system for complex pancreatic image analysis that uses a deep learning segmentation model as a tool, performs automated measurements and generates a report that answers the radiologist's question. Our main contributions are summarized as follows:
\begin{enumerate}
\item We develop PanAnatomyNet, trained on T2-weighted Half-Fourier Acquisition Single-shot Turbo Spin Echo (HASTE) MRI of volunteers from a population-based cohort, for the joint segmentation of the pancreas, incidental PCLs, MPD and CBD.
\item We employ an open-weight VLM for mask refinement, providing it with comprehensive anatomical prior knowledge and applying it separately to the pancreatic head, body and tail.
\item We build PanAgent, which consists of several sub-agents that interpret the radiologist's free-text question, run PanAnatomyNet automatically, measure the anatomical structures, consult a knowledge base of clinical guidelines and generate the final report through a dedicated report agent.
\item We construct PanMR-VQA, a hierarchical VQA benchmark on common pancreatic findings with formal and informal question wordings, and use it to compare PanAgent with a broad range of open-weight VLMs.
\end{enumerate}
All agents are built on open-weight models that can be deployed on premises, so that patient data need not leave the institution, which is an important prerequisite for future clinical translation. Code and question templates will be made publicly available upon acceptance.

\section{Materials and Methods}
\subsection{Dataset}
\label{subsec:dataset}
We used baseline abdominal T2-weighted HASTE MRI scans of 1,000 randomly selected participants from the German National Cohort (NAKO)~\cite{bamberg2015}. The NAKO study was approved by the responsible ethics committees, and written informed consent was obtained from all participants. The dataset was split into training and test sets at a ratio of 9:1 (900 and 100 participants), with equal numbers of PCL-positive and PCL-negative participants in each set. Three radiologists, each with more than five years of experience, manually segmented the pancreas, PCLs, MPD and CBD, serving as the ground truth for training and evaluating PanAnatomyNet (Sect.~\ref{subsec:pananatomynet}). In addition, the number, size and location of PCLs were annotated and the MPD and CBD diameters were measured; these readings served as the ground truth of the VQA benchmark (Sect.~\ref{subsec:vqa}) used to evaluate PanAgent (Sect.~\ref{subsec:panagent}).

\subsection{PanMR-VQA Benchmark}
\label{subsec:vqa}
\begin{figure}[!t]
\centering
\includegraphics[width=\textwidth]{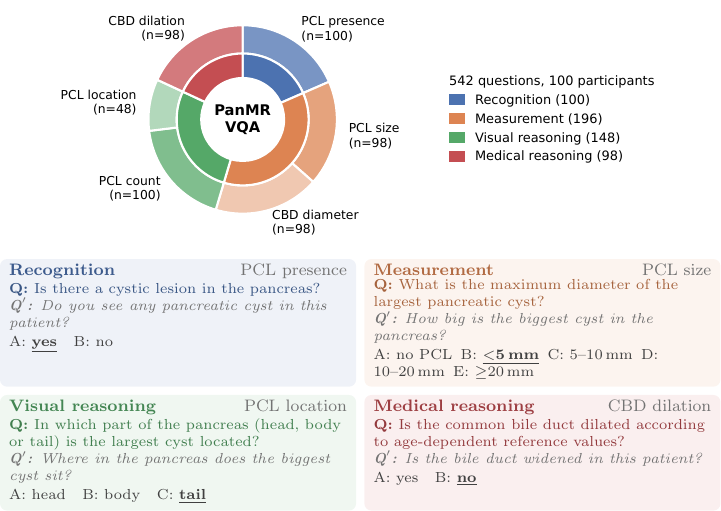}
\caption{Overview of PanMR-VQA. Top: number of questions per level (inner ring) and per question type (outer ring). Bottom: one example per level, in its formal (Q) and informal (Q$'$) wording; the ground-truth answer of one test participant is underlined.}
\label{fig:vqa_dist}
\end{figure}

To evaluate the clinical question answering of PanAgent, we construct PanMR-VQA, a multiple-choice VQA benchmark derived from the radiologists' readings of the 100 test participants (Sect.~\ref{subsec:dataset}).
Following the hierarchical design of DeepTumorVQA~\cite{chen2026deeptumorvqahierarchical3dct}, originally proposed for tumor assessment on CT, we organize six question types into four levels of increasing complexity (Fig.~\ref{fig:vqa_dist}):
(i)~\emph{recognition} of PCLs;
(ii)~\emph{measurement} of the PCL size and the CBD diameter, answered by size category;
(iii)~\emph{visual reasoning} on the number and location of PCLs; and
(iv)~\emph{medical reasoning}, which additionally requires clinical knowledge, e.g., whether the CBD is dilated according to age-dependent reference values~\cite{beyer2023}.
To reflect the variety of real clinical queries, each question type has two templates: a formal wording, as used in radiology reports, and an informal wording, as a clinician might ask in practice (e.g., ``How big is the biggest cyst in the pancreas?'' instead of ``What is the maximum diameter of the largest pancreatic cyst?''). For each participant and question type, one of the two wordings is randomly selected with a fixed seed, to test whether PanAgent can understand the clinical question regardless of its wording.
Questions for which no reference reading is available are excluded, yielding 542 questions in total: 100 for recognition, 196 for measurement, 148 for visual reasoning and 98 for medical reasoning (Fig.~\ref{fig:vqa_dist}). However, since NAKO is a population-based cohort of volunteers rather than a clinical cohort of patients with IPMN or pancreatic cancer, the answers of several question types are strongly imbalanced: for instance, 83 of the 98 CBD diameter questions fall into the smallest category ($<$6\,mm), and only 3 of the 98 participants have a dilated CBD.

\subsection{PanAgent: Knowledge-Guided Multi-Agent Reasoning}
\label{subsec:panagent}
\begin{figure}[!t]
  \centering
  \includegraphics[width=\textwidth,page=1]{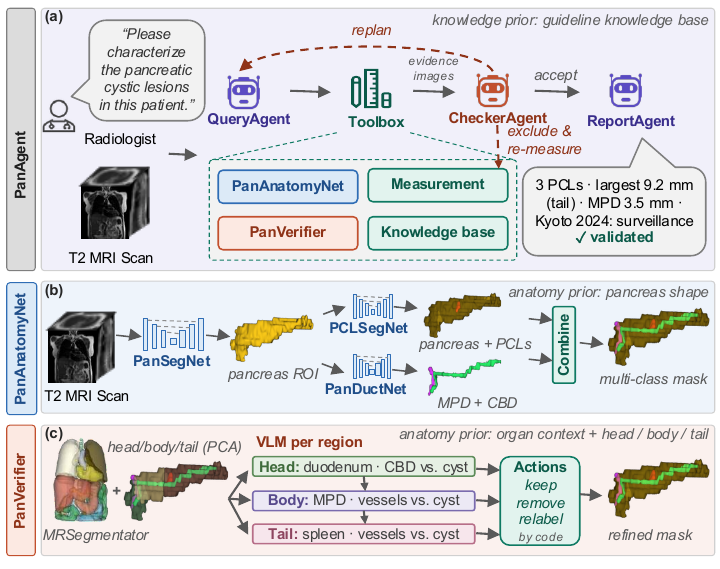}
  \caption{Overview of the proposed framework.
  \textbf{(a) PanAgent:} given a clinical query and a T2-weighted MRI scan,
  the QueryAgent plans the required structures, measurements and guideline
  criteria, which are executed by the toolbox (PanAnatomyNet, PanVerifier,
  measurement scripts and knowledge base); the CheckerAgent inspects the
  findings together with rendered evidence images and accepts them, excludes
  an incorrectly segmented structure, or triggers replanning; the ReportAgent
  generates the final evidence-supported report.
  \textbf{(b) PanAnatomyNet:} PanSegNet segments the pancreas, which then guides
  PCLSegNet and PanDuctNet to segment PCLs and the MPD/CBD; the outputs are
  combined into a multi-class mask.
  \textbf{(c) PanVerifier:} the predicted pancreas is split into head, body and
  tail, and each region is verified sequentially by a VLM with MRSegmentator
  organ masks as anatomical context, targeting typical errors. The proposed actions (keep/remove/relabel) are executed by code to produce the refined mask.}
  \label{fig:overview}
\end{figure}
PanAgent (Fig.~\ref{fig:overview}a) is a multi-agent system following a plan-and-execute paradigm with a verification-driven replanning loop, designed for text-prompted analysis of abdominal MRI scans with a specific focus on the pancreas. It comprises four components. The QueryAgent interprets the clinical query and translates it into an executable plan, specifying the required anatomical structures, measurements and guideline criteria, without access to the image. The toolbox contains PanAnatomyNet (Sect.~\ref{subsec:pananatomynet}), PanVerifier (Sect.~\ref{subsec:panverifier}), deterministic measurement scripts and a knowledge base. The measurement scripts quantify the number of PCLs, the size of each PCL as its maximum in-plane Feret diameter on any axial slice, its location (pancreatic head, body or tail, determined by the region split described in Sect.~\ref{subsec:panverifier}), and the maximum MPD and CBD diameters, derived from the largest inscribed circle on any axial slice. The knowledge base provides guideline criteria together with their literature sources as evidence for the ReportAgent, thereby preventing it from relying on its internal knowledge, which may lead to hallucinations. It is built on the Kyoto guidelines~\cite{ohtsuka2024} for the categorization of PCL size and MPD diameter, and on age-dependent reference values for MPD and CBD diameters~\cite{beyer2023}. The CheckerAgent inspects the findings together with rendered evidence images and either accepts them, excludes an incorrectly segmented structure for re-measurement, or triggers replanning by the QueryAgent, for at most two rounds. Finally, the ReportAgent summarizes the findings and generates a report supported by the evidence and the rendered images. A code-based validator ensures that every number and criterion in the report originates from the measured results and the plan. All agents are instantiated with Qwen3.8-Flash-Next~\cite{qwen_technicalreport,qwen_next} (Qwen3.8-Flash for short; a sparse mixture-of-experts model that activates 6B of its 125B parameters per token) with temperature 0.

\subsection{PanAnatomyNet: Anatomy-Prior Segmentation}
\label{subsec:pananatomynet}
PanAnatomyNet (Fig.~\ref{fig:overview}b) serves as the pretrained vision backbone for the segmentation of pancreatic anatomical structures. It comprises three components. The first is PanSegNet~\cite{zhang2025}, a publicly released model for pancreas segmentation on T2-weighted MRI. The second is PCLSegNet~\cite{zhang2026pclsegnetanatomyawaredeeplearning}, a lightweight, anatomy-aware network for PCL segmentation. For the third component, we employ the same anatomy-aware architecture to train a parallel model exclusively for MPD and CBD segmentation, termed PanDuctNet. Both PCLSegNet and PanDuctNet are guided by the pancreas segmentation produced by PanSegNet, which defines the region of interest (ROI). Both networks are trained on the 900 training participants described in Sect.~\ref{subsec:dataset}. The outputs of PCLSegNet and PanDuctNet are then combined into a multi-class mask, which constitutes the final output of PanAnatomyNet. We adopt this anatomy-aware design rather than a generic nnU-Net~\cite{isensee2021} because of its higher lesion recall (Sect.~\ref{subsec:results_seg}).

\subsection{PanVerifier: Anatomy-Guided VLM Refinement}
\label{subsec:panverifier}
Post-processing based on fixed rules, as adopted in PCLSegNet~\cite{zhang2026pclsegnetanatomyawaredeeplearning}, offers limited generalizability. We therefore additionally introduce PanVerifier (Fig.~\ref{fig:overview}c), a more flexible approach that verifies the predicted masks with the same VLM as used in PanAgent (Qwen3.8-Flash). We first divide the predicted pancreas mask into three parts along its first principal axis obtained by principal component analysis (PCA), and then query the VLM separately for the pancreatic head, body and tail. Common segmentation errors are specified in the system prompt; for example, the predicted pancreas mask frequently includes part of the duodenum and is therefore inaccurate, and fluid within the duodenum is erroneously predicted as a cyst (false positive). To facilitate the VLM's interpretation of the anatomical context, we provide organ segmentations from MRSegmentator~\cite{hntze2024} as prior anatomical knowledge. For each region, the VLM receives all axial slices of that region, extended by two slices beyond the gland for the head and tail, each shown as a row of the T2-weighted image, the predicted segmentation overlay and the MRSegmentator organ outlines, together with an overview of the full axial slices and a text report that quantifies, per slice, the overlap of the predicted mask with the MRSegmentator organs. The regions are processed sequentially, and the findings of earlier regions are passed on to the next one. Specifically, the VLM is assigned a predefined role (``You are an expert abdominal radiologist reviewing an AI segmentation of the pancreatic head [body/tail] on axial T2 HASTE MRI''), verifies the region and subsequently proposes actions, e.g., keeping or removing a slice or a cyst, or relabeling a cyst as pancreas, MPD or CBD. The proposed actions are executed by code to produce the refined mask. In this manner, PanVerifier refines the predicted masks and improves their accuracy to support the overall PanAgent system (Sect.~\ref{subsec:panagent}). To assess the influence of the VLM, we additionally instantiate PanVerifier with the medical-domain MedGemma-27B~\cite{medgemma}.

\section{Experimental Results}
\noindent\textbf{Implementation and evaluation.} PCLSegNet and PanDuctNet are trained with five random seeds; PanVerifier and PanAgent are applied to the predictions of each seed, and results are reported as mean $\pm$ standard deviation over the five runs. Segmentation is evaluated with the Dice similarity coefficient, the normalized surface Dice (NSD, tolerance of 1 voxel) and the 95th percentile Hausdorff distance (HD95). For PCLs, predicted and reference lesions are defined as connected components and matched one-to-one by overlap; a matched prediction counts as true positive (TP), and lesion-level precision, recall and F1 as well as the Dice, NSD and HD95 of the matched lesions are computed from these matches. On PanMR-VQA, we report the accuracy and the balanced accuracy, i.e., the mean recall over the answer options of a question type; questions without a valid answer are counted as wrong.

\subsection{Segmentation and VLM Refinement}
\label{subsec:results_seg}
\begin{figure}[!t]
\centering
\includegraphics[width=\textwidth]{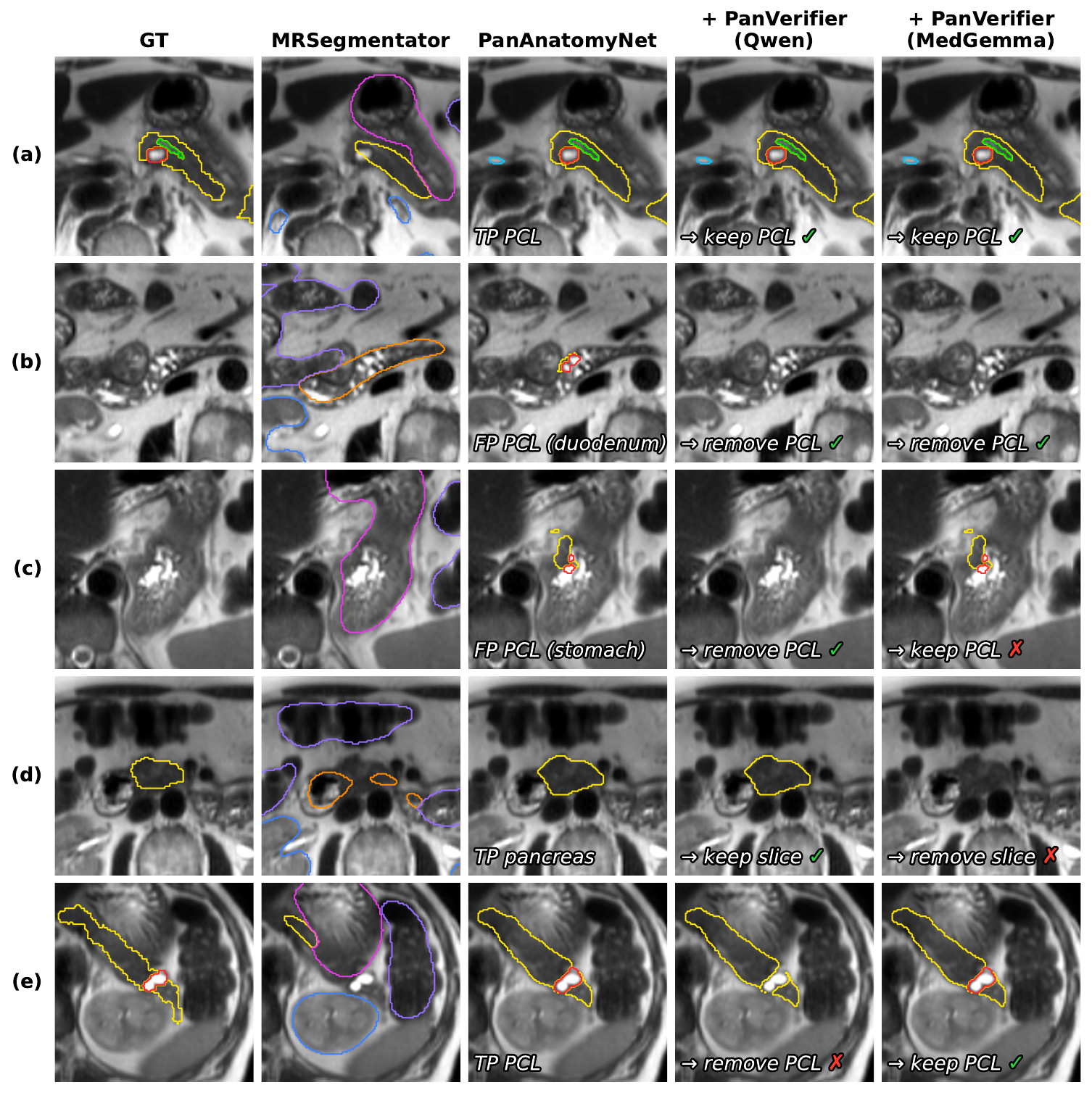}
\caption{Qualitative examples of PanVerifier on the test set. Columns show the ground truth (GT), the MRSegmentator organ masks provided to PanVerifier as anatomical reference, the PanAnatomyNet prediction, and the masks refined by PanVerifier with Qwen and with MedGemma. Contours: pancreas (yellow), PCL (red), MPD (green), CBD (cyan); MRSegmentator: pancreas (yellow), duodenum (orange), stomach (magenta), small bowel and colon (violet), kidney and adrenal gland (blue). The label on the PanAnatomyNet panel states whether the prediction is a true positive (TP) or false positive (FP). In the two PanVerifier columns, the arrow gives the action taken by the VLM, followed by a check mark if the action was correct and a cross if it was wrong. Row (e) shows a failure case of Qwen: a true PCL that was removed.}
\label{fig:panverifier_examples}
\end{figure}

Table~\ref{tab:seg} reports the results of the initial PanAnatomyNet prediction and of the PanVerifier refinement. PanAnatomyNet already delineates the pancreatic anatomy accurately, with an NSD of 0.88 for PCLs and a Dice of 0.87, 0.77 and 0.76 for the pancreas, MPD and CBD, respectively. However, its PCL detection precision is low (0.61), i.e., it produces many false-positive (FP) PCLs, such as fat or fluid in surrounding organs, which may lead to an incorrect diagnosis. To address this problem, we compare PanVerifier with two VLMs, Qwen3.8-Flash and MedGemma-27B, referred to as Qwen and MedGemma in this section. With Qwen, PanVerifier substantially improves precision to 0.72 by reducing the number of FP PCLs from 37.6 to 21.8 on average, while leaving the segmentation of the other structures nearly unchanged. This gain comes at the cost of a slight decrease in recall (0.77 to 0.74), since a few true PCLs are removed by the VLM (see Fig.~\ref{fig:panverifier_examples}e). Overall, the precision gain outweighs this loss in recall. As a result, the F1 score increases from 0.68 to 0.73. In comparison, MedGemma also improves precision (0.69) and F1 (0.70), but to a smaller extent, with a similar decrease in recall (0.73).

We also trained nnU-Net~\cite{isensee2021} on the same data as an alternative segmentation backbone. Both models achieve comparable segmentation quality (matched-PCL Dice 0.71 vs.\ 0.67; NSD 0.88 for both), but their detection behavior differs markedly: nnU-Net produces fewer FP PCLs (6 vs.\ 37.6 $\pm$ 15.7), but detects only 49 of the 71 reference PCLs (lesion-level recall 0.69 vs.\ 0.77 $\pm$ 0.04) and fails to detect any PCL in 10 of the 50 participants with PCLs (patient-level recall 0.80 vs.\ 0.85 $\pm$ 0.03). From a clinical perspective, these two types of error are not equivalent. A false-positive PCL is presented to the reader and can be discarded, either by the radiologist or, as shown above, automatically by PanVerifier. A missed PCL, in contrast, is never presented to the reader and may remain undetected, delaying the surveillance of a potentially premalignant lesion. We therefore adopt the recall-oriented PanAnatomyNet as the segmentation backbone and rely on PanVerifier to improve its precision.

To better illustrate the verification process, Fig.~\ref{fig:panverifier_examples} shows representative examples. In (a), PanAnatomyNet accurately segments the pancreas, MPD and PCL, and both Qwen and MedGemma inspect the PCL and correctly keep it. In (b), PanAnatomyNet mistakes fluid in the duodenum for a PCL and also labels part of the duodenum as pancreas. Qwen identifies these slices as ``the third part of the duodenum (MRSeg 0\% pancreas, 64--100\% duodenum)'' and removes both the pancreas slices and the PCL; MedGemma reaches the same correct decision, stating that the predicted gland ``is actually the duodenum''. In (c), an FP PCL lies in the stomach. The MRSegmentator mask clearly shows the spatial relationship between this prediction and the surrounding anatomy, so Qwen removes it based on the given prior (``C1 lies within gastric lumen/wall''), whereas MedGemma keeps it as a ``round/oval structure within the pancreatic gland''. Similarly, in (d), Qwen correctly keeps a true pancreas slice, which MedGemma removes. Finally, (e) shows a failure case of Qwen: a correctly predicted PCL in the pancreatic tail is classified by Qwen as a renal cyst and removed, whereas MedGemma keeps it because it ``borders the predicted pancreas, and is adjacent to the MPD''.

Taken together, the quantitative and qualitative results show that PanAnatomyNet achieves accurate segmentation of the pancreatic anatomy on MRI. Beyond simple post-processing, PanVerifier reasons over the image and the anatomical prior to identify anatomically implausible predictions, such as PCLs or pancreas slices located in the duodenum or stomach, and provides an explicit rationale for each decision. The refined segmentation therefore provides a more reliable and interpretable basis for the downstream measurements and diagnostic reasoning in PanAgent.

\begin{table}[!t]
\centering
\caption{Segmentation and detection results on the test set (100 participants), reported as mean $\pm$ standard deviation over five training seeds. PCL Dice, NSD and HD95 are computed on matched PCLs; PCL precision, recall and F1 are evaluated at the lesion level. Best in bold, second best underlined (ranked at full precision).}
\label{tab:seg}
\setlength{\tabcolsep}{4pt}
\begin{tabular}{llccc}
\hline
\textbf{Structure} & \textbf{Metric} & \textbf{PanAnatomyNet}
 & \begin{tabular}[c]{@{}c@{}}\textbf{+ PanVerifier}\\\textbf{(Qwen)}\end{tabular}
 & \begin{tabular}[c]{@{}c@{}}\textbf{+ PanVerifier}\\\textbf{(MedGemma)}\end{tabular} \\
\hline
\multirow{6}{*}{\textbf{PCL}}
 & Dice $\uparrow$ & \underline{0.67 $\pm$ 0.02} & \textbf{0.67 $\pm$ 0.01} & 0.66 $\pm$ 0.02 \\
 & NSD $\uparrow$ & \underline{0.88 $\pm$ 0.02} & \textbf{0.88 $\pm$ 0.01} & 0.87 $\pm$ 0.02 \\
 & HD95 (mm) $\downarrow$ & \underline{3.64 $\pm$ 0.22} & \textbf{3.59 $\pm$ 0.16} & 3.85 $\pm$ 0.24 \\
 & Precision $\uparrow$ & 0.61 $\pm$ 0.08 & \textbf{0.72 $\pm$ 0.06} & \underline{0.69 $\pm$ 0.06} \\
 & Recall $\uparrow$ & \textbf{0.77 $\pm$ 0.04} & \underline{0.74 $\pm$ 0.03} & 0.73 $\pm$ 0.04 \\
 & F1 $\uparrow$ & 0.68 $\pm$ 0.04 & \textbf{0.73 $\pm$ 0.03} & \underline{0.70 $\pm$ 0.02} \\
\hline
\textbf{Pancreas} & Dice $\uparrow$ & \underline{0.87 $\pm$ 0.00} & \textbf{0.87 $\pm$ 0.00} & 0.85 $\pm$ 0.01 \\
\textbf{MPD} & Dice $\uparrow$ & \textbf{0.77 $\pm$ 0.00} & \underline{0.76 $\pm$ 0.00} & 0.76 $\pm$ 0.00 \\
\textbf{CBD} & Dice $\uparrow$ & 0.76 $\pm$ 0.01 & 0.76 $\pm$ 0.01 & 0.76 $\pm$ 0.01 \\
\hline
\end{tabular}
\end{table}

\subsection{Clinical Question Answering}
\label{subsec:results_vqa}
We compare PanAgent with seven open-weight VLMs that answer the questions directly from the MRI slices, without access to any tools. Each VLM receives all axial slices covering the predicted pancreas plus two slices cranially and caudally, cropped to a field of view of at least 120\,mm around the pancreas and tiled as $3\times3$ montages with a 10\,mm scale bar (2--4 images per participant), together with the participant's age and sex, as also provided to PanAgent. The compared VLMs are: Qwen3.8-Flash, Qwen3.8-27B~\cite{qwen_technicalreport}, MedGemma-27B, GLM-5.3-Flash~\cite{glm5}, MiMo-V2.6-Pro~\cite{mimo}, DeepSeek-V4.1-Flash~\cite{deepseek} and Apertus-v1.5-70B~\cite{apertus}. In addition, Qwen3.8-Flash and MedGemma-27B are evaluated with the PanAnatomyNet segmentation overlaid as contours on the slices (w/ seg.), resulting in nine baselines. All models receive the same question and answer options, and PanAgent uses Qwen3.8-Flash as backbone.

\begin{figure}[!t]
\centering
\includegraphics[width=0.9\textwidth]{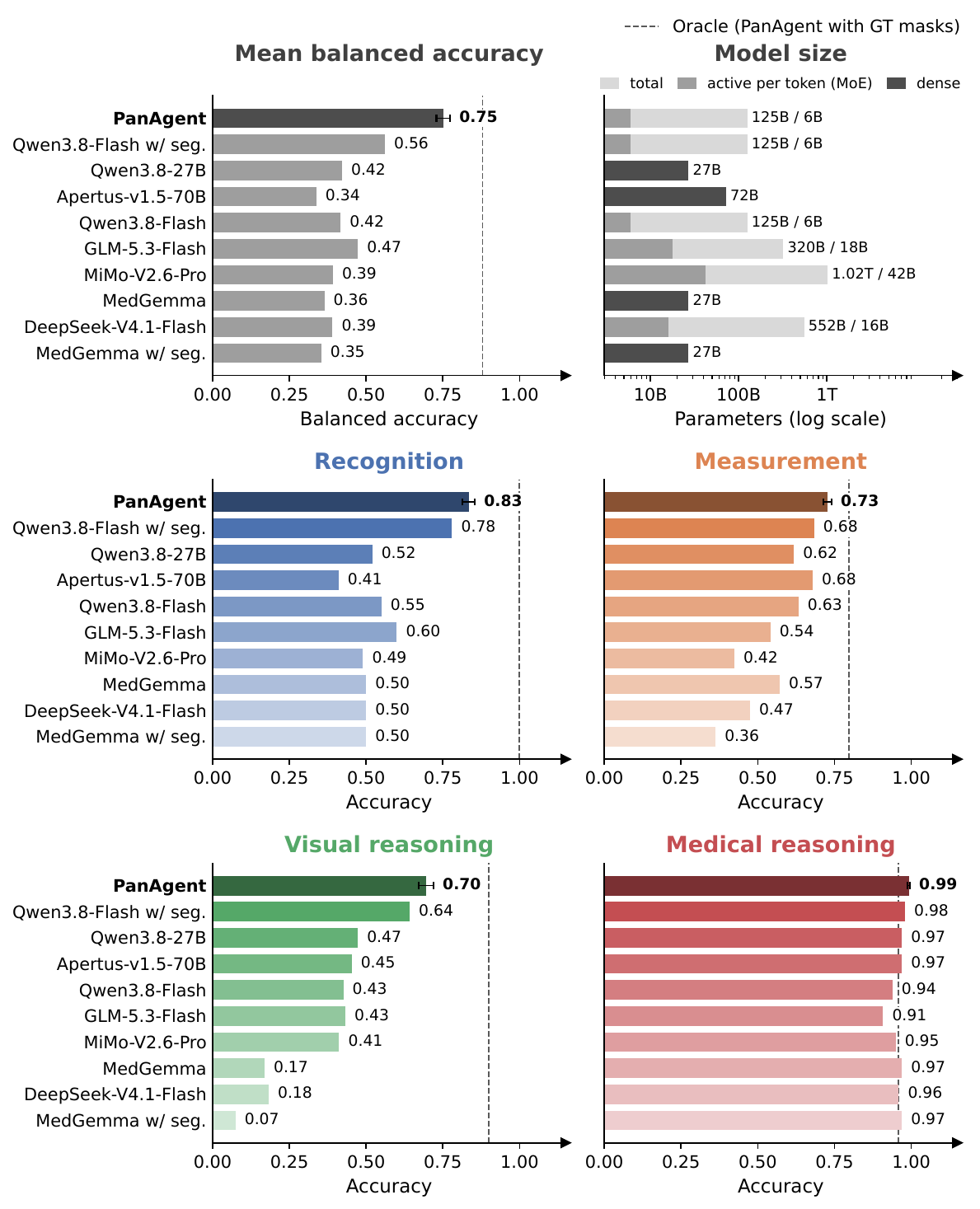}
\caption{Results on PanMR-VQA (542 questions, 100 test participants) for PanAgent and nine VLM baselines. Top left: mean balanced accuracy over the six question types. Top right: total and per-token active parameters (log scale); PanAgent uses Qwen3.8-Flash as backbone. Middle and bottom: accuracy per question level. PanAgent is reported as mean $\pm$ standard deviation over five training seeds; each baseline was run once. Baselines are sorted by overall accuracy, with darker shades indicating higher overall accuracy. ``w/ seg.'': the VLM receives the MRI slices overlaid with the PanAnatomyNet segmentation contours. The dashed line marks the oracle, i.e., PanAgent operating on ground-truth masks.}
\label{fig:vqa_levels}
\end{figure}

Since several question types in PanMR-VQA are strongly imbalanced, we first report the mean balanced accuracy over the six question types (Fig.~\ref{fig:vqa_levels}, top left). PanAgent achieves 0.75 $\pm$ 0.02, compared with 0.56 for Qwen3.8-Flash w/ seg.\ and 0.34--0.47 for the pure VLMs, while the oracle, i.e., PanAgent operating on ground-truth masks, reaches 0.88. The same ranking holds for the overall accuracy, where PanAgent obtains 0.79 $\pm$ 0.02, followed by Qwen3.8-Flash w/ seg.\ (0.74) and Qwen3.8-27B (0.62), with an oracle of 0.89. Across the question levels, PanAgent is the closest to the oracle in recognition, measurement and visual reasoning, with clear margins over the baselines in recognition (0.83 vs.\ 0.78) and visual reasoning (0.70 vs.\ 0.64). The recognition results further reveal two opposite failure modes of the pure VLMs in detecting PCLs: the Qwen models are overly conservative and rarely report a lesion (sensitivity 0.08--0.14, specificity 0.96), whereas MiMo-V2.6-Pro, DeepSeek-V4.1-Flash and GLM-5.3-Flash report a lesion in most participants (sensitivity 0.84--0.86, specificity 0.14--0.34). Neither behavior discriminates between participants with and without PCLs, whereas PanAgent achieves a sensitivity of 0.83 and a specificity of 0.84. Since PanAgent and the pure Qwen3.8-Flash share the same backbone, these gains (0.79 vs.\ 0.62 overall; 0.70 vs.\ 0.43 in visual reasoning) can be attributed to the agentic design, i.e., grounding the answers in tool-based segmentation and quantitative measurements rather than in direct visual inspection alone.

In medical reasoning, all methods reach an accuracy above 0.9, which, however, mainly reflects the low prevalence of CBD dilation in this population-based cohort: only 3 of the 98 test participants have a dilated CBD, so that answering ``no'' for every participant already yields an accuracy of 0.97. PanAgent is the only method that identifies all three dilated cases in every training seed (balanced accuracy 0.996 $\pm$ 0.002), whereas none of the pure VLMs detects any of them and Qwen3.8-Flash w/ seg.\ detects one, corresponding to a balanced accuracy of around 0.5. Given the small number of positive cases, this result should be interpreted with caution, but it illustrates that accuracy alone can mask a complete failure on the clinically relevant minority class.

The comparison among the VLMs yields further insights. First, performance on this task is largely unrelated to model size (Fig.~\ref{fig:vqa_levels}, top right): the largest model, MiMo-V2.6-Pro with about 1T parameters, ranks among the weakest (overall accuracy 0.53), and DeepSeek-V4.1-Flash (552B) and GLM-5.3-Flash (320B) do not outperform the general-purpose 27B to 125B models, all of which lie at about 0.62. Likewise, the medical-domain MedGemma-27B does not outperform general-purpose VLMs of comparable size. Second, anatomical grounding matters more than scale: providing the PanAnatomyNet segmentation as a contour overlay improves Qwen3.8-Flash by 23 percentage points in recognition (0.55 to 0.78) and by 13 points overall (0.62 to 0.74), raising its PCL sensitivity from 0.14 to 0.64, so that it outperforms the dense Qwen3.8-27B at every question level despite activating fewer parameters per token. The remaining gap between Qwen3.8-Flash w/ seg.\ (0.74) and PanAgent (0.79) with the same backbone reflects the additional benefit of quantitative tool use and verification. Finally, the pure VLMs are sensitive to the wording of the questions, e.g., GLM-5.3-Flash and Qwen3.8-Flash lose 11 and 8 percentage points from formal to informal wording, whereas PanAgent remains stable (0.80 vs.\ 0.77), since its answers are derived from measurements rather than from the phrasing of the query, which confirms the motivation for including both wordings in PanMR-VQA (Sect.~\ref{subsec:vqa}).

\section{Conclusions and Future Work}
In this work, we presented PanAgent, an agentic workflow specifically designed for the assessment of pancreatic anatomy on MRI. Its segmentation backbone, PanAnatomyNet, is trained on a large population-based cohort and jointly delineates the pancreas, PCLs, MPD and CBD. By providing a VLM with anatomical prior knowledge, PanVerifier overcomes the limitations of purely vision-based U-shaped networks, removing anatomically implausible predictions with an explicit rationale for each decision. Building on the refined masks, PanAgent translates segmentation into clinically meaningful, measurement-grounded answers to radiologists' free-text queries, with the potential to support faster and more consistent assessment in clinical practice. In addition, our comparison of a broad range of open-weight VLMs on PanMR-VQA shows that anatomical grounding matters more than model scale, which we hope will provide insights for related research. Notably, all components of PanAgent, including the VLMs used for refinement and reasoning, are based on open-weight models; no proprietary model or commercial API is involved. In this study, the models were served on a dedicated research computing infrastructure, and the same models can be deployed entirely on premises. Patient data therefore never need to leave the hospital network, which addresses a key requirement of data protection and makes the system suitable for deployment in clinical environments.

In future work, we will extend the benchmark to clinical cohorts that include IPMN and pancreatic cancer, incorporate additional MRI sequences such as T1-weighted, diffusion-weighted imaging and MRCP, and include longitudinal examinations, so as to support lesion monitoring over time and a more comprehensive diagnostic assessment. In addition, by combining the image with anatomical priors, the VLM could flag regions that are suspicious for a PCL but were not segmented, and thus act as a second reader that reduces the number of missed lesions.

\begin{credits}
\subsubsection{\ackname}
This project was conducted with data (Application No. 204 \& 606)
from the German National Cohort (NAKO) (www.nako.de). The NAKO is funded
by the Federal Ministry of Education and Research (BMBF) {[}project
funding reference numbers: 01ER1301A/B/C, 01ER1511D, 01ER1801A/B/C/D and
01ER2301A/B/C{]}, federal states of Germany and the Helmholtz
Association, the participating universities and the institutes of the
Leibniz Association. We thank all participants who took part in the NAKO
study and the staff of this research initiative.
\end{credits}

\bibliographystyle{splncs04unsort}
\bibliography{mybibliography}

@misc{zhang2026pclsegnetanatomyawaredeeplearning,
      title={{PCLSegNet}: Anatomy-Aware Deep Learning Framework for {MRI}-based Pancreatic Cyst Segmentation and Size Assessment}, 
      author={Hanyi Zhang and Tongyu Wang and Manuel Debic and Markus Wennmann and Johannes Haubold and Tamara Schikowski and Wilfried Reichardt and Fabian Bamberg and Christopher L. Schlett and Steffen Ringhof and Thoralf Niendorf and Tobias Pischon and Michael Leitzmann and Carsten Oliver Schmidt and Mark Oliver Wielpütz and Thomas Kroencke and Josua A. Decker and Stefan N. Willich and Thomas Keil and Rafael Mikolajczyk and Miriam Klauß and Hans-Ulrich Kauczor and Philipp Mayer and Bettina K. Budai},
      year={2026},
      eprint={2611.15278},
      archivePrefix={arXiv},
      primaryClass={cs.CV},
      url={https://arxiv.org/abs/2611.15278}, 
}

@inproceedings{zhou2017,
  author    = {Zhou, Yuyin and Xie, Lingxi and Fishman, Elliot K. and Yuille, Alan L.},
  title     = {Deep Supervision for Pancreatic Cyst Segmentation in Abdominal {CT} Scans},
  booktitle = {Medical Image Computing and Computer Assisted Intervention -- MICCAI 2017},
  series    = {LNCS}, volume = {10435}, pages = {222--230},
  publisher = {Springer}, year = {2017},
  doi       = {10.1007/978-3-319-66179-7_26}
}

@article{abel2021,
  author  = {Abel, Lorraine and Wasserthal, Jakob and Weikert, Thomas and Sauter, Alexander W. and Nesic, Ivan and Obradovic, Marko and Yang, Shan and Manneck, Sebastian and Glessgen, Carl and Ospel, Johanna M. and Stieltjes, Bram and Boll, Daniel T. and Friebe, Bj{\"o}rn},
  title   = {Automated Detection of Pancreatic Cystic Lesions on {CT} Using Deep Learning},
  journal = {Diagnostics}, volume = {11}, number = {5}, pages = {901}, year = {2021},
  doi     = {10.3390/diagnostics11050901}
}

@article{duh2023,
  author  = {Duh, Maria Montserrat and Torra-Ferrer, Neus and Riera-Mar{\'\i}n, Meritxell and Cumelles, D{\'\i}dac and Rodr{\'\i}guez-Comas, J{\'u}lia and Garc{\'\i}a L{\'o}pez, Javier and Fern{\'a}ndez Planas, Mar{\'\i}a Teresa},
  title   = {Deep Learning to Detect Pancreatic Cystic Lesions on Abdominal Computed Tomography Scans: Development and Validation Study},
  journal = {JMIR AI}, volume = {2}, pages = {e40702}, year = {2023},
  doi     = {10.2196/40702}
}

@article{siegel2026,
  author = {{Siegel}, Rebecca L. and {Kratzer}, Tyler B. and {Wagle}, Nikita Sandeep and {Sung}, Hyuna and {Jemal}, Ahmedin},
  title = {{Cancer statistics, 2026}},
  journal = {CA: A Cancer Journal for Clinicians},
  volume = {76},
  number = {1},
  pages = {e70043},
  year = {2026},
  doi = {10.3322/caac.70043}
}

@article{scholten2018,
  author = {{Scholten}, Lianne and {van Huijgevoort}, Nadine C.M. and {van Hooft}, Jeanin E. and {Besselink}, Marc G. and {Del Chiaro}, Marco},
  title = {{Pancreatic Cystic Neoplasms: Different Types, Different Management, New Guidelines}},
  journal = {Visceral Medicine},
  volume = {34},
  number = {3},
  pages = {173--177},
  year = {2018},
  doi = {10.1159/000489641}
}

@article{ohtsuka2024,
  author = {{Ohtsuka}, Takao and {Castillo}, Carlos Fernandez-del and {Furukawa}, Toru and {Hijioka}, Susumu and {Jang}, Jin-Young and {Lennon}, Anne Marie and {Miyasaka}, Yoshihiro and {Ohno}, Eizaburo and {Salvia}, Roberto and {Wolfgang}, Christopher L. and {Wood}, Laura D.},
  title = {{International evidence-based Kyoto guidelines for the management of intraductal papillary mucinous neoplasm of the pancreas}},
  journal = {Pancreatology},
  volume = {24},
  number = {2},
  pages = {255--270},
  year = {2024},
  doi = {10.1016/j.pan.2023.12.009}
}

@article{wang2024,
  author = {{Wang}, Sophie and {Hu}, Zhongxiu and {Li}, Collin and {He}, Xinzi and {Zhu}, Chenglin and {Wang}, Yin and {Sattar}, Usama and {Bazojoo}, Vahid and {He}, Hui and {Blumenfeld}, Jon and {Prince}, Martin},
  title = {{Automatically Detecting Pancreatic Cysts in Autosomal Dominant Polycystic Kidney Disease on MRI Using Deep Learning}},
  journal = {Tomography},
  volume = {10},
  pages = {1148--1158},
  year = {2024},
  doi = {10.3390/tomography10070087}
}

@article{mazor2024,
  author = {{Mazor}, Nir and {Dar}, Gili and {Lederman}, Richard and {Lev-Cohain}, Naama and {Sosna}, Jacob and {Joskowicz}, Leo},
  title = {{MC3DU-Net: a multisequence cascaded pipeline for the detection and segmentation of pancreatic cysts in MRI}},
  journal = {Int. J. Comput. Assist. Radiol. Surg.},
  volume = {19},
  number = {3},
  pages = {423–432},
  year = {2024},
  doi = {10.1007/S11548-023-03020-Y}
}

@article{bamberg2015,
  author = {{Bamberg}, Fabian and {Kauczor}, Hans-Ulrich and {Weckbach}, Sabine and {Schlett}, Christopher L. and {Forsting}, Michael and {Ladd}, Susanne C. and {Greiser}, Karin Halina and {Weber}, Marc-André and {Schulz-Menger}, Jeanette and {Niendorf}, Thoralf and {Pischon}, Tobias and {Caspers}, Svenja and {Amunts}, Katrin and {Berger}, Klaus and {Bülow}, Robin and {Hosten}, Norbert and {Hegenscheid}, Katrin and {Kröncke}, Thomas and {Linseisen}, Jakob and {Günther}, Matthias and {Hirsch}, Jochen G. and {Köhn}, Alexander and {Hendel}, Thomas and {Wichmann}, Heinz-Erich and {Schmidt}, Börge and {Jöckel}, Karl-Heinz and {Hoffmann}, Wolfgang and {Kaaks}, Rudolf and {Reiser}, Maximilian F. and {Völzke}, Henry},
  title = {{Whole-Body MR Imaging in the German National Cohort: Rationale, Design, and Technical Background}},
  journal = {Radiology},
  volume = {277},
  number = {1},
  pages = {206--220},
  year = {2015},
  doi = {10.1148/radiol.2015142272}
}

@article{zhang2025,
  author = {{Zhang}, Zheyuan and {Keles}, Elif and {Durak}, Gorkem and {Taktak}, Yavuz and {Susladkar}, Onkar and {Gorade}, Vandan and {Jha}, Debesh and {Ormeci}, Asli C. and {Medetalibeyoglu}, Alpay and {Yao}, Lanhong and {Wang}, Bin and {Isler}, Ilkin Sevgi and {Peng}, Linkai and {Pan}, Hongyi and {Vendrami}, Camila Lopes and {Bourhani}, Amir and {Velichko}, Yury and {Gong}, Boqing and {Spampinato}, Concetto and {Pyrros}, Ayis and {Tiwari}, Pallavi and {Klatte}, Derk C. F. and {Engels}, Megan and {Hoogenboom}, Sanne and {Bolan}, Candice W. and {Agarunov}, Emil and {Harfouch}, Nassier and {Huang}, Chenchan and {Bruno}, Marco J. and {Schoots}, Ivo and {Keswani}, Rajesh N. and {Miller}, Frank H. and {Gonda}, Tamas and {Yazici}, Cemal and {Tirkes}, Temel and {Turkbey}, Baris and {Wallace}, Michael B. and {Bagci}, Ulas},
  title = {{Large-scale multi-center CT and MRI segmentation of pancreas with deep learning}},
  journal = {Medical Image Analysis},
  volume = {99},
  pages = {103382},
  year = {2025},
  doi = {10.1016/j.media.2024.103382}
}

@misc{hntze2024,
  author = {{Häntze}, Hartmut and {Xu}, Lina and {Mertens}, Christian J. and {Dorfner}, Felix J. and {Donle}, Leonhard and {Busch}, Felix and {Kader}, Avan and {Ziegelmayer}, Sebastian and {Bayerl}, Nadine and {Navab}, Nassir and {Rueckert}, Daniel and {Schnabel}, Julia and {Aerts}, Hugo JWL and {Truhn}, Daniel and {Bamberg}, Fabian and {Weiß}, Jakob and {Schlett}, Christopher L. and {Ringhof}, Steffen and {Niendorf}, Thoralf and {Pischon}, Tobias and {Kauczor}, Hans-Ulrich and {Nonnenmacher}, Tobias and {Kröncke}, Thomas and {Völzke}, Henry and {Schulz-Menger}, Jeanette and {Maier-Hein}, Klaus and {Prokop}, Mathias and {Ginneken}, Bram and {Hering}, Alessa and {Makowski}, Marcus R. and {Adams}, Lisa C. and {Bressem}, Keno K.},
  title = {{MRSegmentator: Multi-Modality Segmentation of 40 Classes in MRI and CT}},
  year = {2024},
  eprint = {2405.06463},
  archiveprefix = {arXiv},
  url = {https://arxiv.org/abs/2405.06463},
  howpublished = {arXiv preprint arXiv:2405.06463}
}

@article{isensee2021,
  author = {{Isensee}, Fabian and {Jaeger}, Paul F. and {Kohl}, Simon A. A. and {Petersen}, Jens and {Maier-Hein}, Klaus H.},
  title = {{nnU-Net: a self-configuring method for deep learning-based biomedical image segmentation}},
  journal = {Nature Methods},
  volume = {18},
  number = {2},
  pages = {203–211},
  year = {2021},
  doi = {10.1038/s41592-020-01008-z}
}

@InProceedings{unet_ori,
author="Ronneberger, Olaf
and Fischer, Philipp
and Brox, Thomas",
editor="Navab, Nassir
and Hornegger, Joachim
and Wells, William M.
and Frangi, Alejandro F.",
title="{U-Net}: Convolutional Networks for Biomedical Image Segmentation",
booktitle="Medical Image Computing and Computer-Assisted Intervention -- MICCAI 2015",
year="2015",
publisher="Springer International Publishing",
address="Cham",
pages="234--241",
isbn="978-3-319-24574-4"
}

@misc{qwen_next,
      title={On the Design of {Qwen3.8-Next} Architecture: Evaluation, Efficiency, and Training Stability}, 
      author = {Qiu, Zihan and Wang, Zekun and others},
      year={2026},
      eprint={2608.30320},
      archivePrefix={arXiv},
      primaryClass={cs.CL},
      url={https://arxiv.org/abs/2608.30320}, 
}

@misc{qwen_technicalreport,
      title={{Qwen3} Technical Report}, 
      author = {Yang, An and Li, Anfeng and others},
      year={2025},
      eprint={2505.09388},
      archivePrefix={arXiv},
      primaryClass={cs.CL},
      url={https://arxiv.org/abs/2505.09388}, 
}

@article{beyer2023,
  author  = {{Beyer}, Georg and {Kasprowicz}, Florian and {Hannemann}, Anke and {Aghdassi}, Ali and {Thamm}, Patrick and {V{\"o}lzke}, Henry and {Lerch}, Markus M. and {K{\"u}hn}, Jens-Peter and {Mayerle}, Julia},
  title   = {{Definition of age-dependent reference values for the diameter of the common bile duct and pancreatic duct on MRCP: a population-based, cross-sectional cohort study}},
  journal = {Gut},
  volume  = {72},
  number  = {9},
  pages   = {1738--1744},
  year    = {2023},
  doi     = {10.1136/gutjnl-2021-326106}
}

@misc{chen2026deeptumorvqahierarchical3dct,
      title={{DeepTumorVQA}: A Hierarchical {3D} {CT} Benchmark for Stage-Wise Evaluation of Medical {VLMs} and Tool-Augmented Agents}, 
      author={Yixiong Chen and Wenjie Xiao and Pedro R. A. S. Bassi and Boyan Wang and Liang He and Xinze Zhou and Sezgin Er and Ibrahim Ethem Hamamci and Zongwei Zhou and Alan Yuille},
      year={2026},
      eprint={2605.09679},
      archivePrefix={arXiv},
      primaryClass={cs.CV},
      url={https://arxiv.org/abs/2605.09679}, 
}

@article{medgemma,
   title={An open vision-language model for diverse medical applications},
   volume={32},
   ISSN={1546-170X},
   DOI={10.1038/s41591-026-04626-w},
   number={10},
   journal={Nature Medicine},
   publisher={Springer Science and Business Media LLC},
   author = {Sellergren, Andrew and Kazemzadeh, Sahar and others},
   year={2026},
   month=Oct, pages={3695–3704} }

@misc{glm5,
      title={{GLM-5}: from Vibe Coding to Agentic Engineering}, 
      author = {{GLM-5 Team} and Zeng, Aohan and others},
      year={2026},
      eprint={2602.15763},
      archivePrefix={arXiv},
      primaryClass={cs.LG},
      url={https://arxiv.org/abs/2602.15763}, 
}

@misc{mimo,
      title={{MiMo-V2.6}: Scaling Reinforcement Learning Towards Self-Improvement}, 
      author = {{Core Team} and Qiao, Zongming and others},
      year={2026},
      eprint={2610.11959},
      archivePrefix={arXiv},
      primaryClass={cs.CL},
      url={https://arxiv.org/abs/2610.11959}, 
}

@misc{deepseek,
      title={{DeepSeek-V4.1-Flash}: Pushing the Limits of {KV} Cache Compression}, 
      author = {{DeepSeek-AI} and others},
      year={2026},
      eprint={2609.19969},
      archivePrefix={arXiv},
      primaryClass={cs.CL},
      url={https://arxiv.org/abs/2609.19969}, 
}

@misc{apertus,
      title={{Apertus} 1.5: From Open Text Models to Open Multimodal Reasoners}, 
      author = {{Project Apertus} and Xu, Yixuan and others},
      year={2026},
      eprint={2610.15542},
      archivePrefix={arXiv},
      primaryClass={cs.CL},
      url={https://arxiv.org/abs/2610.15542}, 
}

\end{document}